\documentclass[conference]{IEEEtran}
\usepackage{times}
\usepackage[numbers,sort&compress]{natbib}
\usepackage{multicol}
\usepackage[bookmarks=true,hidelinks]{hyperref}
\usepackage{amsmath,amssymb}
\usepackage{booktabs}
\usepackage{array}
\usepackage{graphicx}
\usepackage{xspace}
\usepackage[dvipsnames]{xcolor}
\usepackage{tikz}
\usetikzlibrary{positioning,arrows.meta,fit}
\usepackage[capitalize]{cleveref}

\newcommand{\engine}{NablaEngine\xspace}
\newcommand{\sci}[2]{\ensuremath{#1\times10^{#2}}}
\definecolor{oursblue}{RGB}{47,128,237}

\makeatletter
\let\napo@maketitle\@maketitle
\renewcommand{\@maketitle}{\napo@maketitle
\begin{center}\vspace{-2mm}
\includegraphics[height=1.85cm]{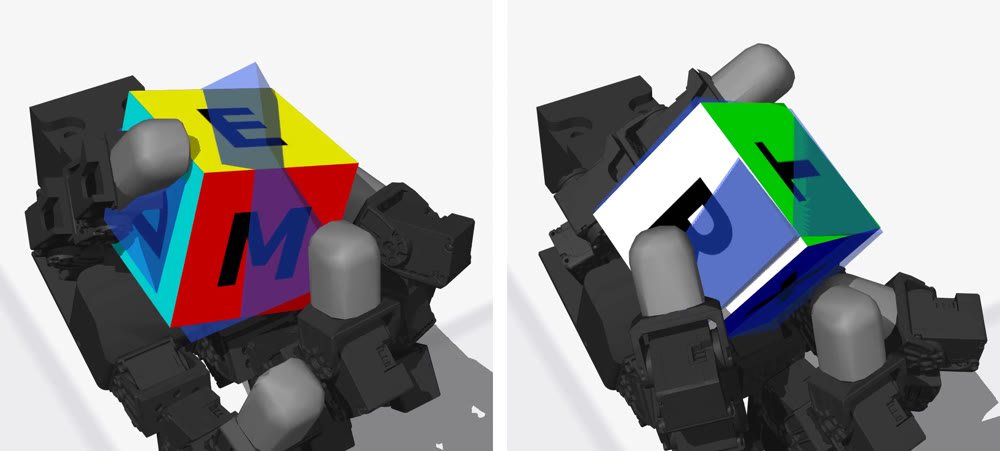}\hfill
\includegraphics[height=1.85cm]{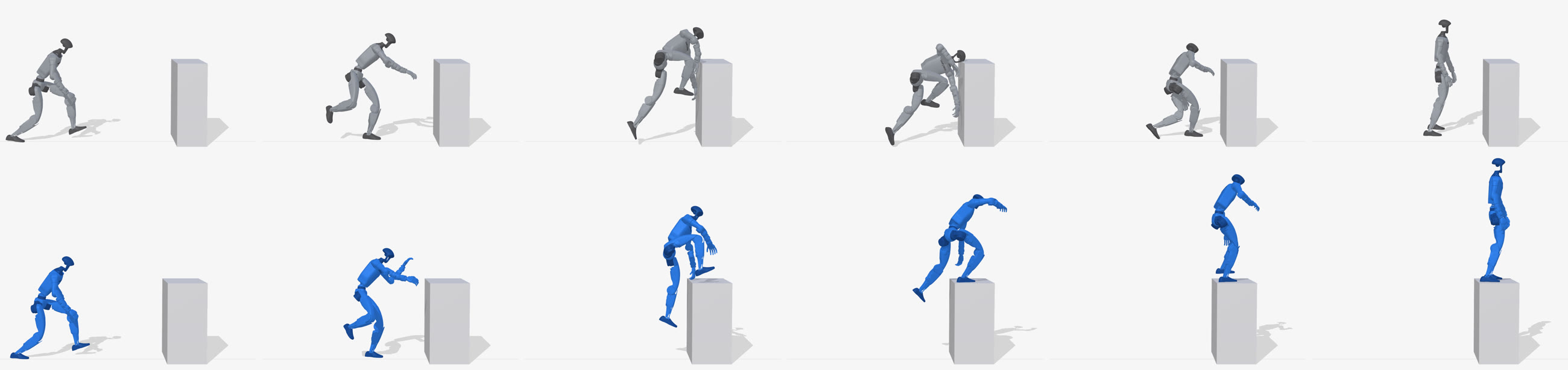}\hfill
\parbox[b][1.85cm][s]{0.75cm}{\raggedleft\tiny\vspace{0.35cm}1.0\,min\vfill \textcolor{oursblue}{\textbf{5.3\,min}}\vspace{0.4cm}}\includegraphics[height=1.85cm]{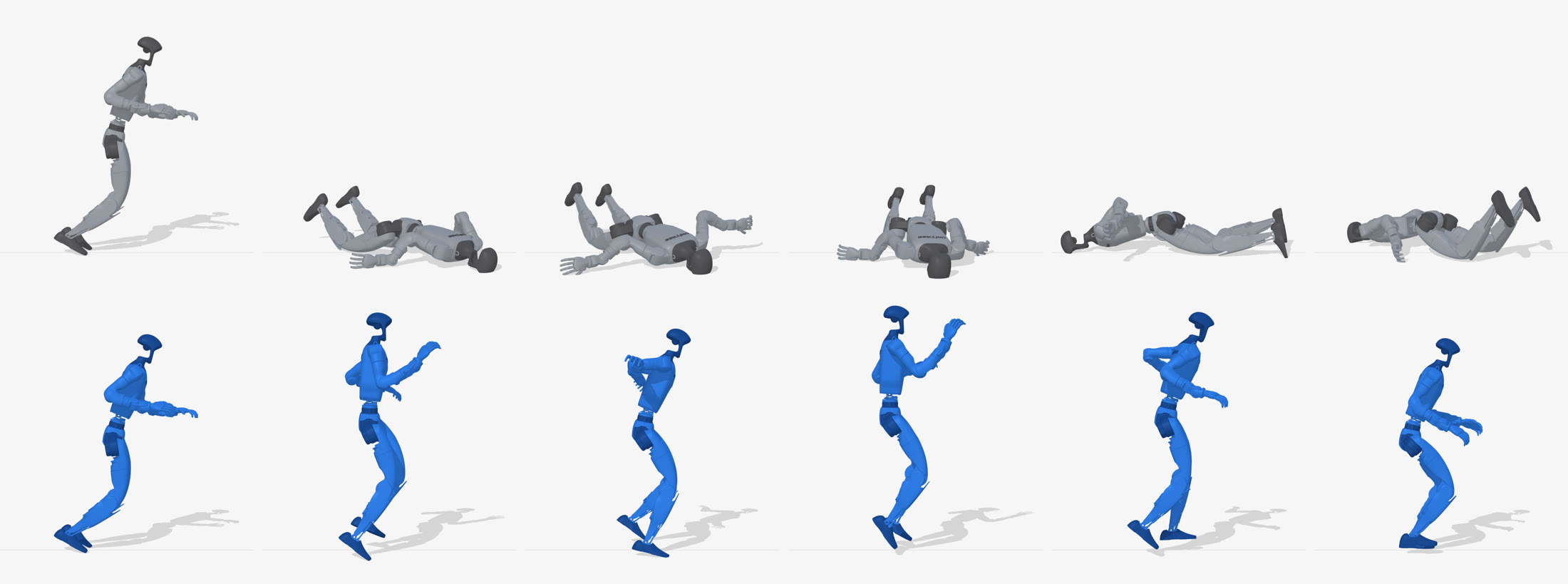}\\[-0.5mm]
\makebox[4.1cm]{\footnotesize (a) in-hand reorientation}\hfill
\makebox[7.8cm]{\footnotesize (b) trajectory correction by gradient search}\hfill
\makebox[5.7cm]{\footnotesize (c) policy learning}
\end{center}
\refstepcounter{figure}\label{fig:teaser}
\noindent{\footnotesize Fig.~\thefigure.~\textbf{Exact gradients of convex soft-contact dynamics in use.} (a) In-hand cube reorientation with a policy trained through gradients (translucent: goal). (b) Gradient-based trajectory correction: failing (top), corrected (bottom). 
(c) Policy learning from scratch on one A100 GPU: 1.0\,min and \textbf{only 5.3\,min}.}\vspace{-1em}
}
\makeatother

\begin{document}

\title{NablaEngine: Efficient Differentiable Simulation with Exact Gradients of Convex Soft-Contact Dynamics for Robotics}

\author{\authorblockN{Weyl Lu\authorrefmark{1},
Shaoxiong Yao\authorrefmark{2},
Gao Zhu\authorrefmark{1},
Weijie Lai\authorrefmark{1} and
Yubei Chen\authorrefmark{1}}
\authorblockA{\authorrefmark{1}University of California, Davis}
\authorblockA{\authorrefmark{2}University of Illinois Urbana-Champaign}}

\maketitle

\begin{abstract}
Differentiable simulation promises to make robot learning, planning and system identification more efficient by
optimizing directly through dynamics. In practice, contact gradients can be expensive to compute, computed for a
different contact model than the one used for simulation, uninformative before contact, and difficult to use through
stiff dynamics or contact transitions. These challenges have motivated smoothed models and sampling-based methods. We
introduce \engine, a GPU physics engine for MuJoCo's convex soft-contact dynamics. We combine implicit
differentiation of the converged contact solve with bitwise replay of collision geometry, a one-warp-per-world
forward pass, and a single kernel that runs the adjoint of a whole control step. The exact backward pass
differentiates the forward dynamics with respect to states, controls and physical parameters, and supported MuJoCo
models run unchanged. On a humanoid benchmark, forward simulation is about five times as fast as MuJoCo Warp on the
same GPU at matched batch sizes up to 4,096 worlds, and the backward pass takes less time than one forward step.
Across the tested contact regimes, the dynamics closely match float64 MuJoCo and the gradients agree with float64
finite differences. These gradients enable planning through frictional contact (90\,\% success on cube carrying
within 0.6\,s of optimization; 17\,\% lower in-hand reorientation error than the best sampling planner by refining
its plans with the gradient), fast training of humanoid tracking and in-hand reorientation policies (whole-body tracking in under
6 minutes on one GPU), trajectory correction through contact (a humanoid onto a 0.86\,m platform in 16 of 18
trials, versus none for the policy alone), and accurate system identification (40 humanoid parameters to
0.16\,\% error in 8\,s).
\end{abstract}\vspace{-0.5em}

\IEEEpeerreviewmaketitle

\section{Introduction}

Differentiable simulation has long promised to turn robot learning, planning and system identification into
first-order optimization: with the simulator's derivative, identification becomes least squares, planning becomes
gradient descent and policy learning follows the gradient of its outcome. Today all three are answered mostly by
sampling: domain randomization and evolutionary search~\cite{yu2019sim2real}, sampling-based
planners with smoothed contact models~\cite{pang2023globalplanning}, and reinforcement learning with millions of
rollouts on GPU simulators~\cite{makoviychuk2021isaacgym,freeman2021brax}.

In practice, exact contact gradients have repeatedly disappointed. They were often too expensive: differentiating a
constrained contact solve by automatic differentiation stores every solver iteration and runs orders of magnitude
slower than simulation~\cite{mjx2023}, and MuJoCo Warp's released versions have no reverse mode~\cite{mjwarp2025}.
Or they were computed for a different contact model than the one robots are simulated with: Nimble differentiates hard
LCP contact on a CPU~\cite{werling2021nimble}, Brax and Dojo their own or relaxed models~\cite{freeman2021brax,howell2022dojo}, and learned world models
are differentiable by construction but approximate the dynamics~\cite{hao2025mosim}.
Even when available, they proved hard to use: flat before contact, discontinuous when contact changes and erratic
through stiff contact~\cite{suh2022differentiable,suh2022bundled}. The field therefore turned to smoothed contact
models~\cite{pang2023globalplanning} or softened backward passes~\cite{paulus2026diffmjx}. We argue that much of this
doubt is tied to the contact models those studies used: hard complementarity, quasi-static hard constraints or stiff
penalty springs with explicit stepping. Convex soft contact with implicit integration, the class MuJoCo uses, is one
Suh et al.\ expected to ``suffer less from stiffness'' but left untested~\cite{suh2022differentiable}.

We revisit the question with a simulator built to remove the first two obstacles and to test the third. Our central
hypothesis is that exact gradients of convex soft-contact dynamics, computed for the simulator robots are already
modeled in and at less than the cost of one more step, turn identification, contact-rich planning and policy learning
into first-order problems solved in seconds to minutes, and that stiffening contact brings the earlier failures back.
We test five consequences, each with a measurement that could refute it (\cref{tab:hyp}): the forward and gradient are
exact and the gradient costs less than a forward (H1); at equal wall clock, exact gradients beat finite differences
and evolutionary search at identifying a humanoid's physical parameters (H2) and gradient-free planners at planning
through friction and intermittent contact (H3); policy-based control trained through them learns in minutes (H4); and
stiffening contact toward rigid removes these gains within one simulator (H5).

\begin{table}[t]
\centering
\caption{\textbf{Each hypothesis has a test that could refute it.} Outcomes are from \cref{sec:exp};
\cref{sec:plan} lists further tests.}
\label{tab:hyp}
\footnotesize
\setlength{\tabcolsep}{3pt}
\begin{tabular}{p{0.07\columnwidth}p{0.47\columnwidth}p{0.38\columnwidth}}
\toprule
& refuted if & outcome \\
\midrule
H1 & next-state error exceeds float32 rounding; gradient error grows in some contact regime; or forward + gradient
     costs $\ge$ two forwards
   & median \sci{8.5}{-7}; gradient medians \sci{3.1}{-5}--\sci{4.3}{-5} in every regime; gradient 0.30--0.61 of a
     forward \\
H2 & finite differences or CMA-ES reach the exact gradient's parameter error at equal wall clock
   & 0.16\,\% vs.\ $>$13\,\% mean error at 8.0\,s \\
H3 & batched gradient-free planners on the same engine match the exact gradient at equal wall clock
   & carry: 90\,\% in 0.6 vs.\ 0.9--1.8\,s (CMA-ES), both 100\,\%; push: 89\,\% (fixed step), 99.2\,\% (decaying) vs.\ 100\,\% \\
H4 & a first-order learner on the gradient needs as long as zeroth-order RL to reach the same control level
   & stays up after 1.6\,min from scratch; PPO's 6\,h level in 1.5\,min, same engine and GPU~\cite{lu2026nablapo} \\
H5 & gradient quality and task success do not change as contact is stiffened toward rigid
   & sysid error ${<}0.2$\,\% $\rightarrow$ 44\,\% as $\tau_c$ falls 0.02\,$\rightarrow$\,0.0025\,s; one-step gradient
     still exact \\
\bottomrule
\end{tabular}
\vspace{-1.8em}
\end{table}

\engine is the system built to test these hypotheses. Its contributions are: (i) a GPU engine for convex soft-contact
dynamics, aligned with MuJoCo so that models from legged robots to a 700-muscle human body run as given, at about five
times the forward throughput of MuJoCo Warp up to 4\,096 worlds; (ii) an exact gradient of each step with respect to
state, control and per-world physical parameters (masses, inertias, damping, armature, actuator gains, contact
impedance, gravity, external wrenches), obtained by differentiating the solver's optimality condition instead of its
iterations and by recomputing every contact exactly as the forward did; (iii) evidence that this gradient identifies
a humanoid's physics and plans through friction in seconds, and trains humanoid tracking and in-hand reorientation
policies; and (iv) an account of when it helps: it loses to sampling where the contact set changes abruptly, and
stiffening contact removes its advantage while one-step gradients stay exact.

\section{Method}

\subsection{Contact models and what their gradients mean}
\label{sec:taxonomy}

A simulator can be viewed as a function $(q^+, v^+) = P(q, v, u, \theta)$ from positions, velocities, controls and
physical parameters to the next state~\cite{werling2021nimble}. In generalized coordinates, a step of length $h$ obeys
\begin{equation}
  M(q)\,(v^+ - v) = h\,\bigl(\tau(q,v,u) - c(q,v)\bigr) + J(q)^\top f,
  \label{eq:eom}
\end{equation}
with mass matrix $M$, bias forces $c$, actuation and passive forces $\tau$, and the Jacobian $J$ of all contact and
other constraints acting through impulses $f$. Everything except $f$ follows from rigid-body algorithms with analytic
derivatives~\cite{featherstone2008rigid}; the contact model defines $f$, and with it what the
derivative of $P$ looks like. \Cref{tab:taxonomy} summarizes the common families. Hard contact imposes complementarity
and Coulomb friction and is solved as a linear or nonlinear complementarity
problem~\cite{stewart1996implicit,anitescu1997formulating,lelidec2024contactmodels}; its solution map jumps at mode
switches and its gradient is flat before contact~\cite{suh2022differentiable,suh2022bundled}, which motivates planning
with smoothed models~\cite{pang2023globalplanning,suh2022bundled} and contact-implicit trajectory
optimization~\cite{posa2014direct}. Penalty contact sets $f$ from penetration with a stiffness $k$; under explicit
stepping, first-order gradient variance grows with $k$~\cite{suh2022differentiable}.

\begin{table}[t]
\centering
\caption{\textbf{Contact models and their derivatives.} This paper computes the exact derivative for the last family
only, with MuJoCo's constraint types and parameters.}
\label{tab:taxonomy}
\footnotesize
\setlength{\tabcolsep}{2pt}
\begin{tabular}{>{\raggedright\arraybackslash}p{0.17\columnwidth}>{\raggedright\arraybackslash}p{0.27\columnwidth}>{\raggedright\arraybackslash}p{0.23\columnwidth}>{\raggedright\arraybackslash}p{0.27\columnwidth}}
\toprule
family & contact impulse $f$ & step map & derivative used \\
\midrule
hard (LCP, NCP) & complementarity $0\le\phi\perp f_n\ge0$, Coulomb cone & piecewise smooth, jumps at mode switches
  & implicit, through the LCP~\cite{werling2021nimble}; of a relaxation~\cite{howell2022dojo} \\
quasi-dynamic convex & cone program (Anitescu relaxation) & quasi-static, piecewise smooth
  & KKT sensitivity with smoothing~\cite{pang2023globalplanning} \\
penalty & spring on penetration, stiffness $k$ & smooth; stiff for large $k$
  & autodiff through steps~\cite{freeman2021brax}; implicit adjoint~\cite{superdex2026} \\
convex soft contact (MuJoCo) & minimizer of the strictly convex cost~\eqref{eq:cost} & unique, continuous; hard as
  $D_e\to\infty$ & autodiff through iterations~\cite{mjx2023,paulus2026diffmjx}; \textbf{ours: implicit, at the converged
  solve} \\
\bottomrule
\end{tabular}
\vspace{-1.5em}
\end{table}

\textbf{Convex soft contact}, the regularized convex formulation introduced with MuJoCo~\cite{todorov2012mujoco,todorov2014convex}, defines the
constrained acceleration as the minimizer of a strictly convex cost,
\begin{equation}
  C(a) = \tfrac12 (a - a_s)^\top M (a - a_s) + \textstyle\sum_e s_e\!\left(J_e a - a^{\mathrm{ref}}_e\right),
  \label{eq:cost}
\end{equation}
with $a_s = M^{-1}(\tau - c)$, where each constraint row $e$ (contact normal or friction direction, joint limit, dry friction, equality) carries a
piecewise-quadratic penalty $s_e$: zero for a separating row, $\tfrac12 D_e x^2$ for an active one, linear where dry
friction saturates. The weight $D_e$ follows from an impedance, and the reference $a^{\mathrm{ref}}_e = -b_e J_e v -
k_e \phi_e$ makes each violation behave as a spring--damper. Strict convexity makes the solution unique and
continuous in the inputs, and hard constraints are recovered as $D_e \to \infty$. Le Lidec et al.\ argue that this compliance impairs the simulation and may alter gradients~\cite{lelidec2024contactmodels}.

\subsection{Scope: the exact gradient of convex soft contact}

We consider only convex soft contact \eqref{eq:cost}. Its constraint types, impedance parameterization and stopping
rule are chosen to agree with MuJoCo so that existing robot models run unchanged and the forward can be checked
against an independent implementation~\cite{mjwarp2025}; the method does not depend on these choices and applies to any
strictly convex, piecewise-quadratic constraint cost solved to convergence. We solve \eqref{eq:cost} by Newton's
method with Hessian $H = M + J_A^\top D_A J_A$ over the rows $A$ on a quadratic piece and an exact line search on the
piecewise-quadratic restriction of $C$, then integrate implicitly in the velocity-dependent joint forces,
$Q\,a_{\mathrm{adv}} = M a^\ast$ with $Q = M + h\,\mathrm{diag}(k_v + d)$. A control step applies $S$ such substeps with
the control held, and many independent worlds of one model advance together. By the \emph{exact} gradient we mean the
derivative of this model's converged step, not of hard contact or of a smoothed surrogate, evaluated at the solver's final iterate with an equation-level adjoint (the
converged-equation referent of~\cite{shu2026samephysics}); it equals the derivative of the executed computation when
the solve has converged.

\subsection{Forward pass: one warp per world}

Each world runs in one warp of 32 threads that walk the kinematic tree one depth level at a time and keep the world's
state in shared memory; the Cholesky factors of $M$, $Q$ and $H$ stay in registers, and the factor of $H$ is reused when
no constraint changed its piece.
\textbf{Two code generators.} The tree engine specializes the design to one floating-base tree with hinge joints and
position servos (up to 64 degrees of freedom), which covers most legged robots and gives the throughput numbers below.
The forest engine generalizes it to several trees with free, hinge and slide joints, tendons, equality constraints,
muscles and activation dynamics, up to 128 degrees of freedom, at a time cost within 4\,\% of the tree engine on the
robots both support (RTX PRO 6000).

\subsection{Reverse pass: implicit differentiation of the converged step}
\setcounter{figure}{1}
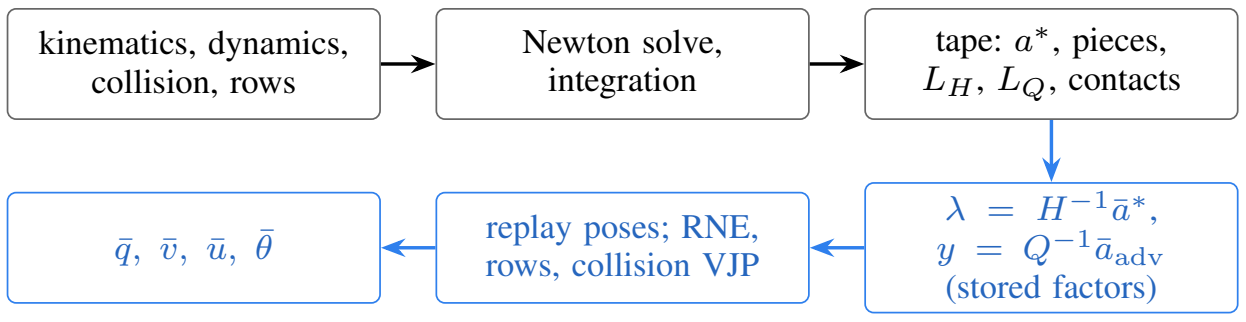
\begin{figure}[t]
\centering
\resizebox{0.92\columnwidth}{!}{%
\begin{tikzpicture}[font=\footnotesize,
  box/.style={draw, rounded corners=2pt, align=center, text width=2.9cm, minimum height=9mm, inner sep=2pt, fill=white},
  fwd/.style={box, draw=black!60},
  bwd/.style={box, draw=oursblue, text=oursblue!80!black},
  arr/.style={-{Stealth[length=2mm]}, thick}]
  \node[fwd] (pre)  at (0,0)   {kinematics, dynamics,\\collision, rows};
  \node[fwd] (post) at (3.5,0) {Newton solve,\\integration};
  \node[fwd] (tape) at (7,0)   {tape: $a^\ast$, pieces,\\$L_H$, $L_Q$, contacts};
  \node[bwd] (ift)  at (7,-1.5)   {$\lambda = H^{-1}\bar a^\ast$, $y = Q^{-1}\bar a_{\mathrm{adv}}$\\(stored factors)};
  \node[bwd] (rne)  at (3.5,-1.5) {replay poses; RNE,\\rows, collision VJP};
  \node[bwd] (out)  at (0,-1.5)   {$\bar q,\ \bar v,\ \bar u,\ \bar\theta$};
  \draw[arr] (pre) -- (post);
  \draw[arr] (post) -- (tape);
  \draw[arr, oursblue] (tape) -- (ift);
  \draw[arr, oursblue] (ift) -- (rne);
  \draw[arr, oursblue] (rne) -- (out);
\end{tikzpicture}}
\caption{\textbf{One forward tape serves an exact reverse pass.} Forward kernels (grey) record the converged
step; one adjoint kernel per control step (blue) reuses stored factors and replays poses and contact geometry bit
for bit.}
\label{fig:adjoint}
\vspace{-1.5em}
\end{figure}

\textbf{Tape.} The forward writes, per world and substep, the input state, the converged acceleration $a^\ast$, the
integrated acceleration $a_{\mathrm{adv}}$, the contact table, the piece of every constraint row, the actuator clamp
mask and the two factors $L_H$ and $L_Q$ (\cref{fig:adjoint}). If the last Newton step changed a piece, the solver
factorizes once more so that $L_H$ is the Hessian at the final point. Forward outputs are bitwise identical with and
without the tape; contact geometry is not stored but replayed.

\textbf{Implicit differentiation.} The backward differentiates each substep's solve at its final iterate, not through
the iterations. In inverse-dynamics form the optimality condition and the integrator read
\begin{align}
  r_1 &= M(q)\,a^\ast + c(q,v) - \tau(q,v,u) - J(q)^\top f(a^\ast,q,v) = 0, \label{eq:r1}\\
  r_2 &= Q(q)\,a_{\mathrm{adv}} - M(q)\,a^\ast = 0, \label{eq:r2}
\end{align}
with row forces $f_e = -D_e(J_e a - a^{\mathrm{ref}}_e)$ on active rows, so that $\partial r_1/\partial a = H$ and
$\partial r_2/\partial a_{\mathrm{adv}} = Q$. Given the output cotangents, the integrator's reverse step yields
$\bar a_{\mathrm{adv}}$; then $y = Q^{-1}\bar a_{\mathrm{adv}}$ (from $L_Q$), $\bar a^\ast = M y$ and
$\lambda = H^{-1}\bar a^\ast$ (from $L_H$). Every input $\xi \in \{q, v, u, \theta\}$ then receives
$\bar\xi = -\lambda^\top \partial r_1/\partial\xi - y^\top \partial r_2/\partial\xi$ plus its direct path, i.e.\ $-\partial\Psi/\partial\xi$
for the scalar $\Psi = \lambda^\top r_1 + y^\top r_2$, a virtual work evaluated with frozen weights $\lambda$ and $y$. Its gradient follows from two recursive Newton-Euler
channels, one at $(v, a^\ast)$ with gravity and one at $(0, a^\ast - a_{\mathrm{adv}})$ for the configuration
dependence of $M$, run root to leaf for the values and leaf to root for the cotangents in one pass; each parent pulls
its children's finished cotangents, so the sweep needs no atomics. Inactive rows contribute nothing: the derivative is
exact for the contact mode the forward took and one-sided at a mode switch.

\subsection{Exact contact-geometry derivatives by bitwise replay}

A contact row depends on $q$ through its Jacobian and through its distance, point and frame.
The adjoint recomputes each recorded contact from replayed poses and differentiates the collision routine itself:
analytic primitives have hand-written vector-Jacobian products, while convex and mesh collision (GJK, EPA and clipping)
is replayed over dual numbers once per pose direction of each geom, following the forward's branches. Replay must
reproduce the forward's bits, which ordinary compilation does not guarantee: the compiler contracts a multiply and an
add into a fused operation depending on context, so the same expression can differ by one unit in the last place
between two kernels. All replayed arithmetic is therefore written with explicitly rounded intrinsics, which are never
contracted. The adjoint checks every replayed contact against the tape and counts any mismatch; no mismatch occurred over the 49\,152 worlds of
the accuracy corpora, nor over two held-out corpora on an RTX PRO 6000 and an H100.

\subsection{Gradient modes and physical parameters}

The exact mode is the derivative of the forward, including at saturated actuators
and nearly meeting capsule axes; an interface mode for training keeps the damping term of saturated actuators and
freezes the normal's rotation in near-degenerate capsule pairs. Both read the same tape.

A build may declare per-world parameters $\theta$: contact impedance and friction of
selected pairs, joint damping, armature and dry friction, body masses, inertias and centres of mass, actuator gains,
gravity and external wrenches. Each enters \eqref{eq:r1}--\eqref{eq:r2} through known terms, so its cotangent is one
more partial of $-\Psi$ (e.g.\ $\bar d_i = -v_i\lambda_i - h\,y_i a_{\mathrm{adv},i}$ for joint damping), accumulated
over substeps. At the model's values a parameter build is bitwise identical to the plain build.

\section{Experiments}
\label{sec:exp}

We first test the properties the uses rest on (H1), then the three uses (H2--H4) and the role of contact compliance (H5). Coverage numbers come from the engine's verification suite on earlier versions with the same solver and gradient.

\textbf{Setup.} Unless stated otherwise the model is a Unitree G1 humanoid (29 actuated joints, 35 velocity dimensions,
502 explicit contact pairs) with a 20\,ms control step of four 5\,ms substeps and 10 Newton iterations. The accuracy reference is MuJoCo C in float64 with 2000 iterations and tolerance
$10^{-13}$, and gradients are compared with float64 central differences of the same step.

\textbf{Fidelity of forward and gradient (H1).} The uses below depend on the gradient being that of the simulator, not of an approximation. Over 16\,384 held-out states from humanoid motion tracking the median relative error of the next velocity is
\sci{8.5}{-7} (99th percentile \sci{1.2}{-5}); raising the iteration count to 50 does not change the median, so the
residual is float32 rounding rather than solver truncation. Errors above $10^{-3}$ occur in 0.57\,\% of states, where
float64 MuJoCo and MuJoCo Warp themselves disagree on the contact set. The vector-Jacobian product's median relative error on smooth states is \sci{3.6}{-5}, \sci{1.0}{-5} and
\sci{1.9}{-6} for positions, velocities and controls, and the same on states with an
active joint limit (\sci{3.8}{-5}), with self-contact (\sci{3.1}{-5}) and, in exact mode, with saturated actuators
(\sci{4.3}{-5}); the worst self-contact cotangents reach cosines of 0.60. No
gradient was non-finite. Per-world parameter gradients match central differences with
median relative errors between \sci{1.0}{-7} and \sci{6.2}{-5} across all fields.

\begin{table}[t]
\centering
\caption{\textbf{The reverse pass costs less than one forward step.} Time per 20\,ms control step of the G1 humanoid
(tree engine), exact-mode vector-Jacobian product; env-steps/s = worlds / forward time.}
\label{tab:speed}
\footnotesize
\setlength{\tabcolsep}{4pt}
\begin{tabular}{lrccc}
\toprule
GPU & worlds & fwd (ms) & fwd + VJP (ms) & env-steps/s \\
\midrule
RTX PRO 6000 & 1\,024 & 0.724 & 0.944 & 1.41\,M \\
 & 4\,096 & 1.199 & 1.780 & 3.41\,M \\
\midrule
H100 & 1\,024 & 0.899 & 1.192 & 1.14\,M \\
 & 4\,096 & 1.70 & 2.73 & 2.41\,M \\
\midrule
B300 & 1\,024 & 0.810 & 1.094 & 1.26\,M \\
 & 4\,096 & 1.466 & 2.348 & 2.79\,M \\
\bottomrule
\end{tabular}
\vspace{-1.8em}
\end{table}

\textbf{Cost (H1).} \Cref{tab:speed} shows that at 4096 worlds on the RTX PRO 6000 the reverse pass costs
0.58\,ms, under half of the 1.20\,ms forward, and 0.33--0.61 of a forward on the H100 and B300.
Against the alternatives on one B300 at equal world counts, the forward runs 4.7--5.6 times faster than MuJoCo
Warp's (128 to 4\,096 worlds), which has no reverse pass in any release. Forward plus gradient runs 92 and 258 times faster than
reverse-mode differentiation of MJX's step with its solver loop rewritten as a scan (128 and 1\,024 worlds). Against the
adjoint proposed for MuJoCo Warp in an open pull request~\cite{mjwarp2025}, measured the same way, our gradient is
8.2--11.4 times faster at equal world counts, and on the same development states its gradient differs from float64
central differences by a median of 0.14 (positions), against $1.7\times10^{-5}$ for ours.

\textbf{Identifying a humanoid's physics (H2).} Calibrating a robot model means finding the physical parameters that reproduce its observed motion, done by
evolutionary search~\cite{yu2019sim2real} or by gradients of differentiable simulators~\cite{paulus2026diffmjx}. We perturb 40 parameters of the humanoid (two body masses, the foot contact
time constant and damping ratio, and armature, stiffness and damping gains of the 12 leg joints) by factors of
$1\pm U(0.2,0.5)$ and record 64 one-second rollouts with the engine at the perturbed values, most of which end in
contact-rich falls. Starting from the nominal model, we minimize a robust loss over 10-step multiple-shooting windows
with Adam~\cite{kingma2015adam}. \Cref{tab:apps} compares the exact gradient with the same optimizer on central
differences and with CMA-ES~\cite{hansen2016cma}, which evaluates its population as parallel worlds, at the same
8.0\,s of time on one B300. The gradient reaches 5\,\% mean error in 0.8\,s, 1\,\% in 1.5\,s and 0.16\,\% at the
budget; finite differences and CMA-ES stay above 13\,\%. With encoder- and IMU-scale observation noise,
masses and gains remain identified to 1--3\,\% while armature and contact impedance are not, which bounds what these
trajectories can reveal rather than what the gradient can.

\begin{table}[t]
\centering
\caption{\textbf{Exact gradients against finite differences and batched gradient-free methods at equal wall clock}
(one B300). Top: mean (max) relative error of 40 humanoid parameters (8.0\,s). Bottom: 1\,s open-loop plans over 256
randomized scenes, budget = the exact run's time (carry 1.95\,s, push 3.47\,s); success = object within 2\,cm of its
goal; $t_{90}$ = time to 90\,\% success (baselines: upper bounds). All methods use fixed settings; the decaying step
was added after this comparison and the baselines were not retuned.}
\label{tab:apps}
\footnotesize
\setlength{\tabcolsep}{4pt}
\begin{tabular}{lcc}
\toprule
system identification & mean error & max error \\
\midrule
Adam, exact gradient (300 it.) & \textbf{0.16\,\%} & \textbf{1.1\,\%} \\
Adam, central diff.\ (48 it.) & 13.9\,\% & 97\,\% \\
CMA-ES (109 generations) & 13.4\,\% & 149\,\% \\
\midrule
planning: carry / push & success, $t_{90}$ & success \\
\midrule
Adam, exact gradient & \textbf{100\,\%}, \textbf{0.62\,s} & 88.7\,\% \\
\quad same, decaying step & -- & 99.2\,\% \\
CMA-ES & \textbf{100\,\%}, ${\le}$1.83\,s & \textbf{100\,\%} \\
predictive sampling & 75.8\,\% & \textbf{100\,\%} \\
MPPI & 76.2\,\% & 96.1\,\% \\
Adam, central diff. & 5.1\,\% & 12.5\,\% \\
\midrule
receding-horizon push (64 worlds) & success & ms / plan \\
\midrule
exact gradient (5 it.) & 93.8\,\% & 69.8 \\
predictive sampling / MPPI (64) & 100\,\% / 100\,\% & 54 / 56 \\
\bottomrule
\end{tabular}
\vspace{-1.8em}
\end{table}

\textbf{Planning through contact (H3).} A two-finger gripper must carry a 4\,cm cube to a goal by moving
only its hand targets, so the cube moves only through friction at the finger pads. Optimizing 50-step open-loop plans
(150 values per scene) in 256 randomized scenes with the exact gradient takes the mean final distance from 7.8\,cm to
0.14\,cm and success from 0 to 100\,\%, passing 90\,\% after 0.62\,s (\cref{tab:apps}). Every baseline runs its
candidates as parallel worlds of the same engine within the same time: CMA-ES also reaches 100\,\% but passes 90\,\% only
after 0.93--1.83\,s (its progress is logged every 10 generations), predictive sampling and MPPI reach 76\,\%, and Adam on central differences 5\,\%. With ten times the budget all sampling methods reach 100\,\% and end closer
to the goal than the gradient (0.017--0.048 vs.\ 0.14\,cm).
Pushing a box, where contact is intermittent, only partly supports H3. With a fixed step the gradient reaches
89\,\% while CMA-ES and predictive sampling reach 100\,\%; with a decaying step it reaches 99.2\,\% and stays above 90\,\%
from 0.70\,s, but sampling stays the most precise (0.055 vs.\ 0.49\,cm mean final distance). Where descent stalls, the
gradient matches float64 finite differences, but the cost jumps within ${\sim}10\,\mu$m as the active contact set
changes: soft contact makes each piece of the cost smooth, not the pieces continuous (\cref{sec:plan}). Gradient search over
per-step action corrections also gets a humanoid terrain-tracking policy onto a 0.86\,m platform in 16 of 18 trials,
where the policy alone succeeds in none (\cref{fig:teaser}b).
In model-predictive in-hand reorientation with an Allegro hand, two exact-gradient steps on the best MPPI sample,
kept only if they lower the cost, give the lowest error tested: 14.0$^\circ$ vs.\ 16.8$^\circ$ for the best
sampling-only planner (four seeds, same B300), at twice its compute.

\textbf{Policy-based control (H4).} The third use of the gradient is training a feedback policy.
$\nabla$PO~\cite{lu2026nablapo} is a first-order policy optimizer that, like SHAC~\cite{xu2022shac}, backpropagates short training windows through
\engine's gradient; it reports reaching the return of a 6\,h PPO run on 40-clip humanoid motion tracking in
1.5\,min, with PPO on the same engine and GPU. To
show how early the gradient pays off, we retrain a whole-body tracking policy from scratch through the engine with the
recipe of~\cite{lu2026nablamimic}, saving a checkpoint every 25 updates (one A100), and roll every checkpoint out on
the same 7\,s running clip. The policy stops falling after 75 updates (1.6\,min of training); at that point it stays up
but lags the reference, with a global body-position error of 66\,cm, which falls to 12\,cm after 300 updates
(5.6\,min). \Cref{fig:teaser}c shows a second run of the same recipe on a jumping clip, also on one A100: it
falls after 1.0\,min of training and completes the jumps after 5.3\,min. Per-sample clipping of the backpropagated action cotangents relative to the batch
median~\cite{lu2026nablapo} is needed even with soft contact: without it, the same run stays up but never tracks
(normalized return 0.66 instead of 0.91 after 1000 updates).
The same learner trains a 16-joint LEAP hand to turn a cube to random goal orientations (MuJoCo Playground's
reorientation task with its model unchanged~\cite{zakka2025playground}; success below 0.1\,rad, after which a new goal is
drawn; \cref{fig:teaser}a). Evaluated in float64 MuJoCo C with Playground's observation
noise, it reaches 5.45 goals per 50\,s (three seeds, 5.09--5.73), against 2.58 (2.21--3.11) for Playground's own PPO
configuration trained in its MJX environment; in that environment the margin shrinks to 4.97 vs.\ 4.10, with
overlapping seed ranges. The two were trained on different GPUs and stacks, so we compare final levels, not training
time.

\textbf{Contact compliance (H5).} We stiffen the humanoid's foot contacts from the default time constant
$\tau_c = 0.02$\,s to MuJoCo's floor of two substeps (0.01\,s) and beyond it with the direct stiffness form (0.005 and
0.0025\,s; 0.00125\,s is unstable in the forward), on one B300. The one-step gradient stays exact at every level (median
relative error $10^{-6}$--$5\times10^{-5}$ against float64 central differences), but over ten control steps the
gradient norms grow by three orders of magnitude. Identification at equal wall clock follows: the gradient's mean parameter error rises from below 0.2\,\% to
7.1\,\%, 19.6\,\% and 44\,\%, while finite differences and CMA-ES stay between 11\,\% and 25\,\%, so below 0.005\,s the
gradient loses its advantage. The carry task stays at 100\,\% down to 0.005\,s; stiffer, the forward no longer holds the cube. Within one
simulator, stiff contact thus reproduces the earlier negative findings, not through inexact gradients but through the
growth of the true multi-step sensitivity: against float64 references the float64 gradient norm over ten steps rises
from 39 to $1.9\times10^4$ at 0.0025\,s, while
the one-step gradient stays within $2\times10^{-4}$ (90th percentile) at every level. In the one-dimensional pushing example of Suh et
al.~\cite{suh2022differentiable}, our contact keeps the first-order variance 4--19 orders of magnitude below their
penalty model's at stiff $k$. For policy learning, stiffening the foot contact to the floor of 0.01\,s leaves
tracking unchanged (return 0.92 with per-sample clipping, 0.66 without); at 0.005\,s, about 5\,\% of per-sample
gradients exceed $10^3$ times the median; without clipping training diverges within 10 updates, and with
it training survives but reaches a return of 0.77 instead of 0.92.

\textbf{Coverage.} Of the 99 MuJoCo Menagerie scenes~\cite{menagerie2022}, 57 run as given and 81 with three-dimensional
contact; fourteen legged robots and a 700-muscle body match the references.

\section{Future work}
\label{sec:plan}

Several tests can be extended. H1: ablations replace exactly rounded replay,
differentiated contact geometry and implicit differentiation by simpler alternatives, and we report the gap to the
derivative of the executed computation and the rate of iteration-cap hits~\cite{shu2026samephysics}. H2: identified
parameters must predict held-out motions under another controller and speed~\cite{shu2026samephysics}. H3: in-hand
reorientation by planning, and for pushing, estimators that cross contact-set jumps~\cite{pang2023globalplanning}.
H5: we rebuild the cube-toss identification of~\cite{paulus2026diffmjx} and the planning tasks
of~\cite{pang2023globalplanning} with exact gradients in otherwise unchanged pipelines.

\section{Limitations}

\engine computes in float32: the forward state has a heavy error tail where MuJoCo's own float64 solvers disagree on the
contact set. The gradient is that of the solver's last iterate; at the iteration cap it is the gradient at a
non-solution, and across contact make-and-break and stick-slip transitions it is one-sided. Ball joints, six-dimensional
contacts, weld and flex constraints, height fields other than terrain, fluid forces and models beyond 128 degrees of
freedom are not supported. Determinism is bitwise run to run on an unshared GPU but not across GPU architectures or
compiler versions, and for box-box contacts the contact order can change when another process shares the GPU.
Receding-horizon planning is not yet real time.

\section{Conclusion}

NablaEngine makes accurate gradients of convex soft-contact dynamics inexpensive to compute. It combines implicit differentiation of the converged contact solve, bitwise collision replay, and a GPU megakernel for the control-step adjoint. The backward pass differentiates the forward model and costs less than another forward step in the tested humanoid configurations. Experiments demonstrate rapid parameter recovery from simulated trajectories, frictional planning, and policy learning for humanoids and dexterous hands. Gradient-based corrections also improve existing policies and sampled plans.

These results show that derivative accuracy alone does not guarantee effective optimization. Stiffening contact amplifies multi-step sensitivity and can eliminate the identification advantage while one-step gradients remain accurate. Abrupt contact changes remain challenging, with sampling performing better in the pushing experiments. Effective use of gradients therefore depends on contact compliance, optimization horizons, clipping, and step sizes. Refining sampled plans improves precision with additional computation, suggesting complementary roles for sampling and gradients. NablaEngine provides a foundation for developing such combinations to make robot learning, planning, and model calibration more efficient and precise.

\newpage
\bibliographystyle{plainnat}
\bibliography{references}

\begin{thebibliography}{28}
\providecommand{\natexlab}[1]{#1}
\providecommand{\url}[1]{\texttt{#1}}
\expandafter\ifx\csname urlstyle\endcsname\relax
  \providecommand{\doi}[1]{doi: #1}\else
  \providecommand{\doi}{doi: \begingroup \urlstyle{rm}\Url}\fi

\bibitem[Anitescu and Potra(1997)]{anitescu1997formulating}
Mihai Anitescu and Florian~A. Potra.
\newblock Formulating dynamic multi-rigid-body contact problems with friction
  as solvable linear complementarity problems.
\newblock \emph{Nonlinear Dynamics}, 14\penalty0 (3):\penalty0 231--247, 1997.
\newblock \doi{10.1023/A:1008292328909}.

\bibitem[Featherstone(2008)]{featherstone2008rigid}
Roy Featherstone.
\newblock \emph{Rigid Body Dynamics Algorithms}.
\newblock Springer, 2008.

\bibitem[Freeman et~al.(2021)Freeman, Frey, Raichuk, et~al.]{freeman2021brax}
C.~Daniel Freeman, Erik Frey, Anton Raichuk, et~al.
\newblock Brax -- a differentiable physics engine for large scale rigid body
  simulation.
\newblock In \emph{Neural Information Processing Systems Datasets and
  Benchmarks Track}, 2021.

\bibitem[{Google DeepMind}(2023)]{mjx2023}
{Google DeepMind}.
\newblock {MuJoCo XLA (MJX)}.
\newblock Software, part of MuJoCo 3, 2023.

\bibitem[{Google DeepMind} and {NVIDIA}(2025)]{mjwarp2025}
{Google DeepMind} and {NVIDIA}.
\newblock {MuJoCo Warp}.
\newblock \url{https://github.com/google-deepmind/mujoco_warp}, 2025.

\bibitem[Hansen(2016)]{hansen2016cma}
Nikolaus Hansen.
\newblock The {CMA} evolution strategy: A tutorial.
\newblock \emph{arXiv preprint arXiv:1604.00772}, 2016.

\bibitem[Hao et~al.(2025)Hao, Lu, Xu, and Chen]{hao2025mosim}
Chenjie Hao, Weyl Lu, Yifan Xu, and Yubei Chen.
\newblock Neural motion simulator: Pushing the limit of world models in
  reinforcement learning.
\newblock In \emph{IEEE/CVF Conference on Computer Vision and Pattern
  Recognition (CVPR)}, pages 27608--27617, 2025.

\bibitem[Howell et~al.(2022)Howell, Le~Cleac'h, Br{\"u}digam,
  et~al.]{howell2022dojo}
Taylor~A. Howell, Simon Le~Cleac'h, Jan Br{\"u}digam, et~al.
\newblock Dojo: A differentiable physics engine for robotics.
\newblock arXiv:2203.00806, 2022.

\bibitem[Kingma and Ba(2015)]{kingma2015adam}
Diederik~P. Kingma and Jimmy Ba.
\newblock Adam: A method for stochastic optimization.
\newblock In \emph{International Conference on Learning Representations
  (ICLR)}, 2015.

\bibitem[Le~Lidec et~al.(2024)Le~Lidec, Jallet, Montaut,
  et~al.]{lelidec2024contactmodels}
Quentin Le~Lidec, Wilson Jallet, Louis Montaut, et~al.
\newblock Contact models in robotics: A comparative analysis.
\newblock \emph{IEEE Transactions on Robotics}, 40:\penalty0 3716--3733, 2024.
\newblock \doi{10.1109/TRO.2024.3434208}.

\bibitem[Lu and Chen(2026)]{lu2026nablamimic}
Weyl Lu and Yubei Chen.
\newblock $\nabla${Mimic}: Ultra-efficient humanoid control with differentiable
  simulation.
\newblock \emph{arXiv preprint arXiv:2610.41654}, 2026.

\bibitem[Lu et~al.(2026)Lu, Zhu, Lai, et~al.]{lu2026nablapo}
Weyl Lu, Gao Zhu, Weijie Lai, et~al.
\newblock $\nabla${PO}: Ultra-efficient policy optimization through environment
  gradients.
\newblock \emph{arXiv preprint arXiv:2611.39503}, 2026.

\bibitem[Makoviychuk et~al.(2021)Makoviychuk, Wawrzyniak, Guo,
  et~al.]{makoviychuk2021isaacgym}
Viktor Makoviychuk, Lukasz Wawrzyniak, Yunrong Guo, et~al.
\newblock Isaac gym: High performance {GPU}-based physics simulation for robot
  learning.
\newblock In \emph{Neural Information Processing Systems Datasets and
  Benchmarks Track}, 2021.

\bibitem[{Meta Reality Labs Research}(2026)]{superdex2026}
{Meta Reality Labs Research}.
\newblock Project {SuperDex}.
\newblock \url{https://github.com/facebookresearch/project_superdex}, 2026.

\bibitem[Pang et~al.(2023)Pang, Suh, Yang, and Tedrake]{pang2023globalplanning}
Tao Pang, H.~J.~Terry Suh, Lujie Yang, and Russ Tedrake.
\newblock Global planning for contact-rich manipulation via local smoothing of
  quasi-dynamic contact models.
\newblock \emph{IEEE Transactions on Robotics}, 39\penalty0 (6):\penalty0
  4691--4711, 2023.
\newblock \doi{10.1109/TRO.2023.3300230}.

\bibitem[Paulus et~al.(2026)Paulus, Geist, Schumacher,
  et~al.]{paulus2026diffmjx}
Anselm Paulus, A.~Ren{\'e} Geist, Pierre Schumacher, et~al.
\newblock Differentiable simulation of hard contacts with soft gradients for
  learning and control.
\newblock In \emph{International Conference on Learning Representations
  (ICLR)}, 2026.
\newblock URL \url{https://openreview.net/forum?id=2EGtfFwxx8}.

\bibitem[Posa et~al.(2014)Posa, Cantu, and Tedrake]{posa2014direct}
Michael Posa, Cecilia Cantu, and Russ Tedrake.
\newblock A direct method for trajectory optimization of rigid bodies through
  contact.
\newblock \emph{The International Journal of Robotics Research}, 33\penalty0
  (1):\penalty0 69--81, 2014.
\newblock \doi{10.1177/0278364913506757}.

\bibitem[Shu et~al.(2026)Shu, Huang, Chen, et~al.]{shu2026samephysics}
Lei Shu, Zizhou Huang, Yunuo Chen, et~al.
\newblock Same physics, different gradients: A state-of-the-art report on
  differentiable physics simulation.
\newblock arXiv:2611.12162, 2026.

\bibitem[Stewart and Trinkle(1996)]{stewart1996implicit}
David~E. Stewart and Jeffrey~C. Trinkle.
\newblock An implicit time-stepping scheme for rigid body dynamics with
  inelastic collisions and {Coulomb} friction.
\newblock \emph{International Journal for Numerical Methods in Engineering},
  39\penalty0 (15):\penalty0 2673--2691, 1996.
\newblock
  \doi{10.1002/(SICI)1097-0207(19960815)39:15<2673::AID-NME972>3.0.CO;2-I}.

\bibitem[Suh et~al.(2022{\natexlab{a}})Suh, Pang, and Tedrake]{suh2022bundled}
H.~J.~Terry Suh, Tao Pang, and Russ Tedrake.
\newblock Bundled gradients through contact via randomized smoothing.
\newblock \emph{IEEE Robotics and Automation Letters}, 7\penalty0 (2):\penalty0
  4000--4007, 2022{\natexlab{a}}.
\newblock \doi{10.1109/LRA.2022.3146931}.

\bibitem[Suh et~al.(2022{\natexlab{b}})Suh, Simchowitz, Zhang, and
  Tedrake]{suh2022differentiable}
Hyung Ju~Terry Suh, Max Simchowitz, Kaiqing Zhang, and Russ Tedrake.
\newblock Do differentiable simulators give better policy gradients?
\newblock In \emph{International Conference on Machine Learning (ICML)},
  2022{\natexlab{b}}.

\bibitem[Todorov(2014)]{todorov2014convex}
Emanuel Todorov.
\newblock Convex and analytically-invertible dynamics with contacts and
  constraints: Theory and implementation in {MuJoCo}.
\newblock In \emph{IEEE International Conference on Robotics and Automation
  (ICRA)}, pages 6054--6061, 2014.

\bibitem[Todorov et~al.(2012)Todorov, Erez, and Tassa]{todorov2012mujoco}
Emanuel Todorov, Tom Erez, and Yuval Tassa.
\newblock {MuJoCo}: A physics engine for model-based control.
\newblock In \emph{IEEE/RSJ International Conference on Intelligent Robots and
  Systems (IROS)}, pages 5026--5033, 2012.

\bibitem[Werling et~al.(2021)Werling, Omens, Lee, et~al.]{werling2021nimble}
Keenon Werling, Dalton Omens, Jeongseok Lee, et~al.
\newblock Fast and feature-complete differentiable physics engine for
  articulated rigid bodies with contact constraints.
\newblock In \emph{Robotics: Science and Systems (RSS)}, 2021.
\newblock \doi{10.15607/RSS.2021.XVII.034}.

\bibitem[Xu et~al.(2022)Xu, Makoviychuk, Narang, et~al.]{xu2022shac}
Jie Xu, Viktor Makoviychuk, Yashraj Narang, et~al.
\newblock Accelerated policy learning with parallel differentiable simulation.
\newblock In \emph{International Conference on Learning Representations
  (ICLR)}, 2022.

\bibitem[Yu et~al.(2019)Yu, Kumar, Turk, and Liu]{yu2019sim2real}
Wenhao Yu, Visak C.~V. Kumar, Greg Turk, and C.~Karen Liu.
\newblock Sim-to-real transfer for biped locomotion.
\newblock In \emph{IEEE/RSJ International Conference on Intelligent Robots and
  Systems (IROS)}, pages 3503--3510, 2019.
\newblock \doi{10.1109/IROS40897.2019.8968053}.

\bibitem[Zakka et~al.(2022)Zakka, Tassa, and {MuJoCo Menagerie
  Contributors}]{menagerie2022}
Kevin Zakka, Yuval Tassa, and {MuJoCo Menagerie Contributors}.
\newblock {MuJoCo Menagerie}: A collection of high-quality simulation models
  for {MuJoCo}.
\newblock Software, 2022.

\bibitem[Zakka et~al.(2025)Zakka, Tabanpour, Liao, Haiderbhai,
  et~al.]{zakka2025playground}
Kevin Zakka, Baruch Tabanpour, Qiayuan Liao, Mustafa Haiderbhai, et~al.
\newblock Demonstrating {MuJoCo Playground}.
\newblock In \emph{Robotics: Science and Systems}, 2025.

\end{thebibliography}

\end{document}